\documentclass[runningheads]{llncs}
\usepackage[T1]{fontenc}
\usepackage{url}
\usepackage{graphicx}
\usepackage{subcaption}

\usepackage{amssymb}
\usepackage{amsmath}
\usepackage{siunitx}
\newcommand{\x}{\mathbf{x}}
\newcommand{\R}{\mathbb{R}}
\newcommand{\N}{\mathbb{N}}

\begin{document}
%
\title{Learning with Small Data by Transferring Marginal Effects from Large Data}
%
\titlerunning{Learning with Small Data by Transferring Marginal Effects from Large Data}
%
\author{Yann Claes\inst{1} \and
Pierre Geurts\inst{1} \and
V\^an Anh Huynh-Thu\inst{1}}
%
\authorrunning{Y. Claes, P. Geurts, V.A. Huynh-Thu}
%
\institute{Montefiore Institute, University of Liège, Liège, Belgium}
%
\maketitle              
\begin{abstract}
While current deep learning applications are trained on vast amounts of data, there still exist domains for which only limited amounts of high-quality data are easily available, for example in healthcare or biological applications where acquiring such data can be costly. However, partial information about the input-output relationship could be available in abundance, for instance through pairs of easily measurable features and their corresponding output value on which we can fit a partial model, or through some given model of this partial relationship. In such a setting
, we derive a principled approach to learn a model robust to data scarcity, by constraining modulations of this partial model. 
In particular, on a range of regression problems, we show that our approach consistently yields high-performance models in low-data regimes against several baselines.

\end{abstract}
\section{Introduction}
Over the past decades, practitioners have developed deep learning techniques with increasing applicability to various domains, the critical requirement to all such applications being the availability of abundant training data. Yet, there exist domains for which access to high-quality datasets remains limited, for example in healthcare where large curated datasets are harder to find \cite{shaikhina2015machine,razzak2017deep,bansal2022systematic,upadhyay2024advances}, being too costly to generate or for privacy reasons. 

With scarce training data, deep learning models are more prone to overfitting, and a common solution is to rely on data augmentation. Such techniques are mostly applied to image modalities \cite{frid2018gan,sajjad2019multi,lashgari2020data} and they typically enhance both dataset size and quality by leveraging more information from the training data through specific transformations of the input images. However, for problems defined by tabular data, augmentation techniques \cite{onishi2023rethinking,cui2024tabular} remain an unreliable perspective due to the structure and complexity inherent to such data. Indeed, manual enhancing from available table pools does not solve the issue of cost, and generative methods cannot be truly trusted in terms of sample quality.

Another way to improve model robustness and sample efficiency is through the use of prior knowledge, as is done in physics-informed machine learning (ML). For instance, one could assume having access to some first-principles model and impose a particular interaction structure between the prior model and the ML model \cite{yin2021augmenting,dona2022constrained,claes2025hybrid}. Physical properties can be directly integrated into the statistical models, a common example being physics-informed neural networks (PINNs) \cite{raissi2019physics,farea2025using}, or ML models can also be nudged to respect some physical laws by introducing regularization constraints in the loss function \cite{zhang2018deep,jia2019physics,beucler2021enforcing}. In the field of explanation-guided learning, prior knowledge can take various forms: feature importance values \cite{rieger2020interpretations}, regions of importance \cite{mitsuhara2019embedding,ismail2021improving,zhang2024megl} or even properties that the model should satisfy \cite{wu2020regional,erion2021improving}. It has been shown that using explanation knowledge could help improve performance with limited training data \cite{gao2022aligning,gao2022res}. 
Nevertheless, all these techniques require the definition of prior (algebraic) knowledge about the considered problem, which is not always available.


Instead of parametric prior knowledge, one could have access to auxiliary data characterizing the same problem. This kind of setting is for instance common with two-phase studies \cite{hidiroglou1998use,chatterjee2003pseudoscore} where inexpensive information on a few covariates is collected for a large population, from which a smaller subset of interest is then selected for the measurement of more detailed covariates. More generally, we assume access to larger amounts of cheap auxiliary data relating a subset of the features to the output, which allows to train a partial model (or alternatively direct access to such a partial model from prior knowledge).
In such a setting, we propose a method that fits a model (called the marginal plot, or M-plot, as introduced in \cite{apley2020visualizing}) on the large incomplete sample,  which is then modulated by functions learned from the smaller sample with appropriate regularization such that their combined effect does not deviate too much from the M-plot. On a range of regression problems, both synthetic and real-world, we show that the models obtained with our training approach steadily outperform multiple baselines, and we also evaluate the impact of our modulation and regularization individually. 

The rest of the paper is organized as follows. In Section \ref{sec:methodology}, we formalize the scope of the problem along with our training approach, which we motivate theoretically. In Section \ref{sec:related_work}, we position our work against related works. In Section \ref{sec:experiments}, we empirically demonstrate the impact of our approach and study the effect of both our architecture as well as the regularization constraint.

\section{Methodology}
\label{sec:methodology}
In this section, we first formalize the class of problems that we study. Then, we provide some background about marginal plots and derive our training approach.

\subsection{Problem statement}
Let us define the regression problem,
\begin{equation*}
    y = f(\x) + \varepsilon,
\end{equation*}
with $y \in \R$ and $\x \in \R^d$, $d \in \N_+$, drawn from a distribution $p(\x,y)$ and let $\varepsilon \sim \mathcal{N}(0, \sigma^2)$ be some Gaussian noise. Let us assume that we have access to two different databases characterizing the same problem,
\begin{itemize}
    \item $\textit{LS}_l = \{(\x_{i,k}, y_i)\}_{i=1}^{N_l}$,
    \item $\textit{LS}_s = \{(\x_i, y_i)\}_{i=1}^{N_s}$,
\end{itemize}
with $N_l \gg N_s$ and where $\x_k \subset \x$ is some subset of features. Both $\textit{LS}_l$ and $\textit{LS}_s$ are drawn from $p(\x, y)$, i.e., $\textit{LS}_l$ can be seen as a dataset in which only some covariates $\x_k$ have been measured due to time/cost issues. Let us also assume some differentiable ML model $h^{\theta}(\x)$ where $\theta \in \R^{d_{\theta}}$ is a trainable parameter vector, e.g., a multilayer perceptron (MLP). We want to learn $\theta^*$ such that,
\begin{equation}
    \theta^* = \arg\min_{\theta}\mathbb{E}_{\x, y}[(h^\theta(\x) - y)^2].
\end{equation}

\subsection{Marginal plots}

\begin{definition}
    Let $\x_k$ be some subset of features of interest and $\x_{-k}$ its complement, with $\x_k \cup \x_{-k} = \x$, then the marginal plot (M-plot) of a function $f(\x)$ on $\x_k$ is defined as \cite{apley2020visualizing},
    \begin{align}
    \label{eq:mplot_definition}
        \textit{M}(f,\x_k) &= \mathbb{E}_{\x_{-k} \mid \x_{k}}\left[f(\x_k, \x_{-k})\right], \nonumber\\ 
        &= \int f(\x_k, \x_{-k}) p(\x_{-k} \mid \x_{k}) d\x_{-k},
    \end{align}
    with $p(\x_{-k} \mid \x_k)$ the conditional distribution of $\x_{-k}$ given $\x_k$.
\end{definition}

In other words, the M-plot of a model $f$ given certain values for a subset of features $\x_k$ describes the average response of the model at those values. 

Taking back the regression problem from the previous section, one can show that $M(f, \x_k)$, i.e. the M-plot of the true, unknown function $f$, is the best least-squares model $h_k^*(\x_k)$ regressing $y$ using only $\x_k$ \cite{hastie2009elements}, defined as:
\begin{equation}
\label{eq:optimal_hk_formal}
h_k^* = \arg\min_{h_k} \mathbb{E}_{\x, y} [ (h_k(\x_k) - y)^2 ].
\end{equation}
Indeed, we can decompose the joint expectation in (\ref{eq:optimal_hk_formal}) by conditioning on $\x_k$,
\begin{equation}
\label{eq:joint_decomposed}
    \mathbb{E}_{\x, y} [ (h_k(\x_k) - y)^2 ] = \mathbb{E}_{\x_k} [ \mathbb{E}_{y \mid \x_k} [ (h_k(\x_k) - y)^2] ].
\end{equation}
To minimize the global expectation, it is sufficient to minimize the inner conditional expectation in (\ref{eq:joint_decomposed}) for every possible value of $\x_k$. We can write,
\begin{align*}
&\phantom{{}={}} \mathbb{E}_{y \mid \x_k} [ (h_k(\x_k) - y)^2 ]\\ 
&= \mathbb{E}_{y \mid \x_k} [ ( (h_k(\x_k) - \mathbb{E}_{y \mid \x_k}[y]) + (\mathbb{E}_{y \mid \x_k}[y] - y) )^2 ], \\
&= \mathbb{E}_{y \mid \x_k} [ (h_k(\x_k) - \mathbb{E}_{y \mid \x_k}[y])^2 ] 
+ \mathbb{E}_{y \mid \x_k} [ (\mathbb{E}_{y \mid \x_k}[y] - y)^2] \\
&\quad + 2\,\mathbb{E}_{y \mid \x_k} [ (h_k(\x_k) - \mathbb{E}_{y \mid \x_k}[y])(\mathbb{E}_{y \mid \x_k}[y] - y)].
\end{align*}
We can notice that the cross-product vanishes (the first factor is a constant given $\x_k$ and the second is zero), whereas the first term is a constant given $\x_k$. Hence, the equation simplifies to,
\begin{equation*}
    \mathbb{E}_{y \mid \x_k} [ (h_k(\x_k) - y)^2 ] = (h_k(\x_k) - \mathbb{E}_{y \mid \x_k}[y])^2 + \mathbb{E}_{y \mid \x_k} [ (\mathbb{E}_{y \mid \x_k}[y] - y)^2].
\end{equation*}
The second term corresponds to the variance of $y$ given $\x_k$ and is thus irreducible. To minimize the mean-squared error, we must choose an $h_k(\x_k)$ that forces the first term towards zero, i.e., 
\begin{equation*}
h_k^*(\x_k) = \mathbb{E}_{y \mid \x_k} [y].
\end{equation*}
Given that $y = f(\x) + \epsilon$ and $\mathbb{E}_{\epsilon \mid \x_k}[\epsilon] = 0$, we can write,
\begin{align}
    h_k^*(\x_k) &= \mathbb{E}_{\x_{-k}\mid \x_k} [f(\x_k, \x_{-k})],\nonumber\\
    &= M(f, \x_k).
\end{align}

\subsection{Training approach}


We start by fitting a model $h_k^\phi(\x_k)$ on $\textit{LS}_l$, with $\phi \in \R^{d_{\phi}}$, hence obtaining
\begin{equation*}
    \hat{h}_k^\phi(\x_k) \approx M(f, \x_k),
\end{equation*}
given that $\textit{LS}_l$ is of finite size. We then leverage this large-sample M-plot estimate in two ways. First, we fit on $LS_s$ a model $h^\theta(\x)$ of the following form, inspired by \cite{perez2018film}:
\begin{equation}\label{eq:htheta}
    h^\theta(\x) = (1 + \gamma^{\theta_\gamma}(\x)) \cdot \hat{h}_k^{\phi}(\x_k) + \beta^{\theta_\beta}(\x).
\end{equation}
where $\gamma$ and $\beta$ respectively act as \textit{scaling} and \textit{shifting} functions. The choice of $(1 + \gamma^{\theta_\gamma})$ ensures that the model is initialized close to the M-plot estimate when $\gamma$ and $\beta$ are initialized close to 0, which constitutes a decent starting point when only few data samples are available.

Second, as a way to reduce overfitting, we would like to constrain the shape of the M-plot of the final model $h^\theta$ to be close to $\hat{h}_k^{\phi}$, i.e., we would like, 
\begin{align}
\label{eq:true_mplot_constraint}
    \forall \x_k:\mathbb{E}_{\x_{-k} \mid \x_k}[h^\theta(\x_k, \x_{-k})] &= \hat{h}_k^{\phi}(\x_k), \\ &\approx M(f, \x_k)\nonumber,
\end{align}
which is equivalent to minimizing, for all $\x_k$,
\begin{align*}
    (\mathbb{E}_{\x_{-k} \mid \x_k}[h^\theta(\x_k, \x_{-k})] - \hat{h}_k^{\phi}(\x_k))^2.
\end{align*}
However, in a finite-sample setting, estimating the left-hand side of \eqref{eq:true_mplot_constraint} is generally impossible as we do not have access to enough pairs to reasonably approximate the conditional expectation. We therefore propose to regularize the shape of $h^\theta$ by penalizing \textit{sample-wise} deviations from the M-plot estimator $\hat{h}_k^\phi$, i.e.,
\begin{equation}
\label{eq:mplot_constraint}
    \mathcal{L}_{M}(h^\theta, \hat{h}_k^\phi) = \mathbb{E}_{\x}[(h^\theta(\x_k, \x_{-k}) - \hat{h}_k^{\phi}(\x_k))^2],
\end{equation}
which gives the final training objective,
\begin{align}
\label{eq:complete_objective}
    \mathcal{L}(h^\theta, \hat{h}_k^\phi, y) = \mathcal{L}_{mse}(h^\theta, y) + \lambda_{M}\mathcal{L}_M(h^\theta, \hat{h}_k^\phi),
\end{align}
where $\mathcal{L}_{mse} = \mathbb{E}_{\x, y}[(h^\theta(\x) - y)^2]$ and $\lambda_{M}$ is a regularization coefficient. In practice, both $\mathcal{L}_{mse}$ and $\mathcal{L}_M$ are estimated through sample means computed on the small dataset $\textit{LS}_s$, respectively,
\begin{align}
    \label{eq:sample_mse}
    \hat{\mathcal{L}}_{mse}(h^\theta, y) &= \frac{1}{N_s} \sum_{i=1}^{N_s} (h^\theta(\x_i) - y_i)^2, \\
    \label{eq:sample_mplot_mse}
    \hat{\mathcal{L}}_M(h^\theta, \hat{h}_k^\phi) &= \frac{1}{N_s} \sum_{i=1}^{N_s} (h^\theta(\x_i) - \hat{h}_k^\phi(\x_{i,k}))^2.
\end{align}

\subsection{Asymptotic analysis of the loss function}

The following two results characterize the solution of (\ref{eq:complete_objective}) in the asymptotic (population) setting, i.e., assuming infinite training sample sizes ($N_s=N_l=\infty$).

\begin{theorem}
    The minimizer of $\mathcal{L}$ is $h^*(\x) = \frac{f(\x)+ \lambda_M M(f, \x_k)}{1+\lambda_M}$.
\end{theorem}
\begin{proof}
    We are looking for $h(\x)$ that minimizes,
    \begin{align*}
        \mathbb{E}_{\x}\left[\mathbb{E}_{y | \x}[(h(\x) - y)^2]+\lambda_M (h(\x)-\hat{h}_k^\phi(\x_k))^2\right].
    \end{align*}
    In the asymptotic setting, note that $\hat{h}_k^\phi(\x_k) = M(f, \x_k)$. Assuming that we can choose each value $h(\x)$ independently, we want to find, for all $\x$,
    \begin{align*}
        h^*(\x) = \arg\min_{h(\x)} \left[\mathbb{E}_{y|\x}[(h(\x) - y)^2]+ \lambda_M (h(\x) - M(f, \x_k))^2 \right].
    \end{align*}
    If we cancel the derivative of the loss according to $h(\x)$, one gets,
    \begin{align*}
        \mathbb{E}_{y|\x} [2(h^*(\x) - y)] + \lambda_M 2(h^*(\x)-M(f, \x_k))= 0,
    \end{align*}
    which yields,
    \begin{equation}
        h^*(\x) = \frac{f(\x)+ \lambda_M M(f, \x_k)}{1+\lambda_M}.
    \end{equation}
    \qed
\end{proof}
As could be expected from a regularization constraint, we can notice that the optimal model $h^*(\x)$ will be pushed towards $M(f, \x_k)$ for larger values of $\lambda_{M}$.

\begin{corollary}
    The M-plot of the minimizer $h^*(\x)$ is exactly $M(f, \x_k)$.
\end{corollary}
\begin{proof}
    Recall the definition of $h^*(\x)$,
    \begin{equation*}
        h^*(\x) = \frac{f(\x)+ \lambda_M M(f, \x_k)}{1+\lambda_M}.
    \end{equation*}
    The M-plot of $h^*(\x)$ is given by,
    \begin{align}
        M(h^*, \x_k) &= \frac{1}{1 + \lambda_M}(M(f, \x_k) + \lambda_M M(M(f, \x_k))), \nonumber\\
        &= \frac{1}{1 + \lambda_M} (M(f, \x_k) + \lambda_M M(f, \x_k)), \nonumber\\
        &= M(f, \x_k).
    \end{align}
    \qed
\end{proof}
We thus observe that, asymptotically, training a model to minimize \eqref{eq:complete_objective} actually fulfills the desired constraint defined in \eqref{eq:true_mplot_constraint}, whatever the value of $\lambda_M$.

\section{Related work}
\label{sec:related_work}
Our framework is conceptually close to varying-coefficient models \cite{hastie1993varying}, if we were to remove $\x_k$ from the modulating functions. Indeed, the resulting model $h(\x) = (1 + \gamma(\x_{-k})) \cdot h_k(\x_k) + \beta(\x_{-k})$ would then be an affine transformation of $h_k(\x_k)$. The main difference is that for varying-coefficient models, $h_k(\x_k)$ would rather be a fixed set of predictors, whereas it is a learned model obtained from a large database in our approach. Furthermore, our method comes with regularization constraints to reduce overfitting.

Several works studied problems with two datasets of different sizes and features. In the setting of two-phase studies, \cite{chatterjee2016constrained} tackles maximum likelihood estimation (MLE) of a model $f(y \mid x,z)$ from a small internal study with complete covariates $(x, z, y)$, by exploiting the parameters of a big-data model $g_\theta(y \mid x)$. However, its constraint controls $f$ through a score function defined from $g_\theta$, whereas ours enforces M-plot preservation through least-squares regularization of the modulating functions. \cite{chen2015data} consider a two-database setting but the larger database is composed of biased outputs rather than partial observations. Similarly, \cite{jin2023modular} leverage conditional independence structure by using an auxiliary dataset, yet both works tackle a very different problem setting and are limited to linear models.

If we consider $h_k$ to be a physical signal, then enforcing the structure of the model to be $h_k$ modulated by $\gamma$ and $\beta$ amounts to traditional residual learning methods (setting $\gamma$ to 0) as done in \cite{yin2021augmenting,dona2022constrained,claes2025hybrid}. If $h_k$ represented some physical property about the inputs $\x_k$, then regularization towards $h_k$ could be seen as enforcing the model to respect such properties \cite{zhang2018deep,jia2019physics,beucler2021enforcing}. However, such methods rely on the definition of a parametric prior physical model. More generally, our approach can be linked to hybrid physics-data models \cite{parish2016paradigm,willard2020integrating,daw2022physics}, if $h_k$ was to be combined with the modulators differently than through the identity mapping, for instance by being fed as input to the data-driven model, as introduced in stacked generalization \cite{wolpert1992stacked}. We will include residual learning and stacking as baselines in our experiments in the next section.

\section{Experiments}
\label{sec:experiments}

In this section, we compare on several regression problems (both synthetic and real-world) the predictive performance of our modulating approach (named hereafter "Modulated (C)") to the following baselines:
\begin{itemize}
    \item Stacked learning, i.e. an MLP taking as additional input the output of $\hat{h}_k^\phi$ and trained with the standard MSE loss $\mathcal{L}_{mse}$,
    \item $\hat{h}_k^\phi$, the M-plot estimator,
    \item MLP (C), i.e. when $h^\theta$ is a standard MLP trained with the regularized loss $\mathcal{L} = \mathcal{L}_{mse} + \lambda_M \mathcal{L}_M$,
    \item An MLP trained with the loss $\mathcal{L}_{mse}$, but regularized with dropout $(p = 0.3)$ and weight decay ($\lambda = 0.01$).
\end{itemize}
All MLPs except $\gamma^{\theta_\gamma}$ and $\beta^{\theta_\beta}$ are 3-layered MLPs of decreasing hidden layer sizes (128, 64, and 32 units) whereas $\gamma^{\theta_\gamma}$ and $\beta^{\theta_\beta}$ are set to MLPs of 2 layers (16 and 8 units). MLPs are implemented using PyTorch \cite{paszke2019pytorch}. For all models, we optimize the learning rate in $\{\num{5e-2}, \num{5e-3}\}$, and for all regularized approaches, we optimize $\lambda_M$ in $\{0.15, 0.25, 0.5, 0.75, 1, 1.5\}$.

For each real-world problem, we fit a random forest model \cite{breiman2001random} using scikit-learn \cite{scikit-learn} to evaluate feature importances. We then select one or a few important variables to constitute $\x_k$, depending on the total number of available features, create datasets accordingly, and standardize both inputs and outputs. In order to select the optimal model, for each baseline, we evaluate $\hat{\mathcal{L}}_{mse}$ on a validation set of size equal to the corresponding training set. Eventually, we evaluate the predictive performance of all baselines by estimating $\hat{\mathcal{L}}_{mse}$ on a test set.

\subsection{Product problem}
We consider the following problem,
\begin{align*}
    y = 15 x_0^3 \cos(\pi x_0) \frac{(x_1 - 1)^2}{2} + \sum_{j=2}^{9}0 x_j + \varepsilon,
\end{align*}
where features are correlated with zero mean, variances and covariances equal to $0.5$ and $0.25$, respectively, and $\varepsilon \sim \mathcal{N}(0, 1)$. We set the size of the large dataset to $N_l = 1500$ samples, and construct the latter as $\textit{LS}_l = \{(x_0, y)\}_{i=1}^{N_l}$. For the small database, we study different training sizes $N_s$, namely 150, 100 and 50. We fix the size of the test set to $10\,000$ samples.
\begin{figure}
    \centering
    \includegraphics[width=\linewidth]{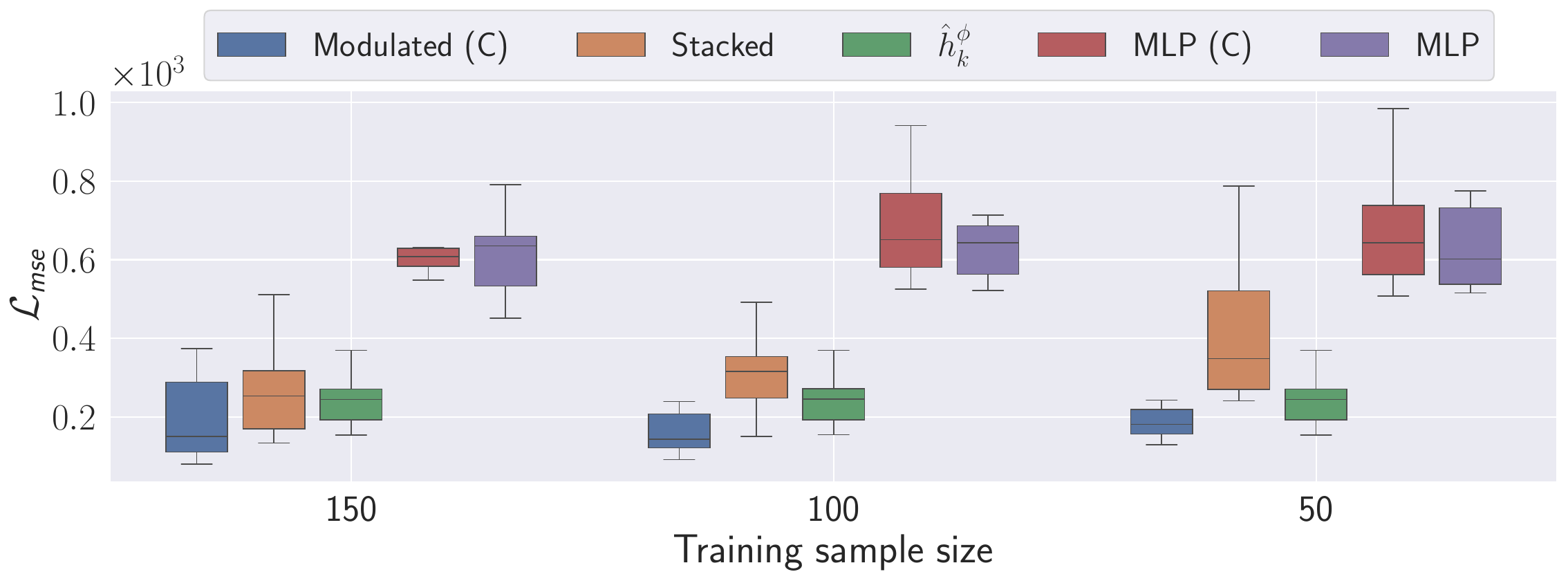}
    \caption{Evolution of $\mathcal{L}_{\textit{mse}}$ w.r.t. training sample size, on the product problem. Boxplots summarize the results on the test set, over 10 randomly selected datasets.}
    \label{fig:product_mse}
\end{figure}

We observe in Figure \ref{fig:product_mse} that all the baselines that leverage information from $\textit{LS}_l$ perform better than the uninformed MLP (purple), except for the MLP constrained w.r.t. $\hat{h}_k^\phi$ (red). This observation suggests that using $\mathcal{L}_M$ as sole regularization technique to train an MLP from scratch is not sufficient to learn a model robust to data scarcity conditions. The M-plot estimator $\hat{h}_k^\phi$ is actually a well-performing model, which is due to the fact that the most important part of the input signal depends on $x_0$. 
Finally, we observe that our modulated architecture outperforms all other approaches, indicating that it better grasps the interaction between $x_0$ and $x_1$.

\subsection{Real-world problems}
For all problems, we set the size of the large dataset to $N_l = 5000$ randomly selected samples. For the small database, we compare the performance when training on $N_s = 150, 100$ and 50 training samples (also randomly selected). The remaining samples serve as test set. We first provide a brief description of each problem and the features selected as $\x_k$, then we discuss the obtained results.

\subsubsection{Datasets}
\paragraph{Beijing housing dataset}
This dataset contains features related to transactions in the housing market, whose goal is to predict the total price of a house \cite{lianjia2017beijing}. In particular, it includes information related to the architecture (number of living rooms, kitchens, etc.) as well as some supplementary information about the transaction. We decided to include all features concerning the parts of the house (number of rooms of each type), the square footage, along with its latitude and longitude, the number of active days on the market and the number of followers of the transaction, for a total of 10 features. For this problem, we used the two most important features as $\x_k$, i.e., the square footage of the house along with its latitude.

\paragraph{Bike sharing demand dataset}
This dataset collects weather and seasonal features with hourly counts of bike rentals \cite{bike_sharing_275}. We use the dataset version curated for regression as presented in \cite{grinsztajn2022tree}, containing six numerical features: hour and month as time-related features, and wind speed, relative humidity, temperature and feels-like temperature as weather features. In this scenario, we used the hour as covariate $\x_k$, the latter also being the variable of highest importance.

\begin{figure}
    \centering
    \includegraphics[width=\linewidth]{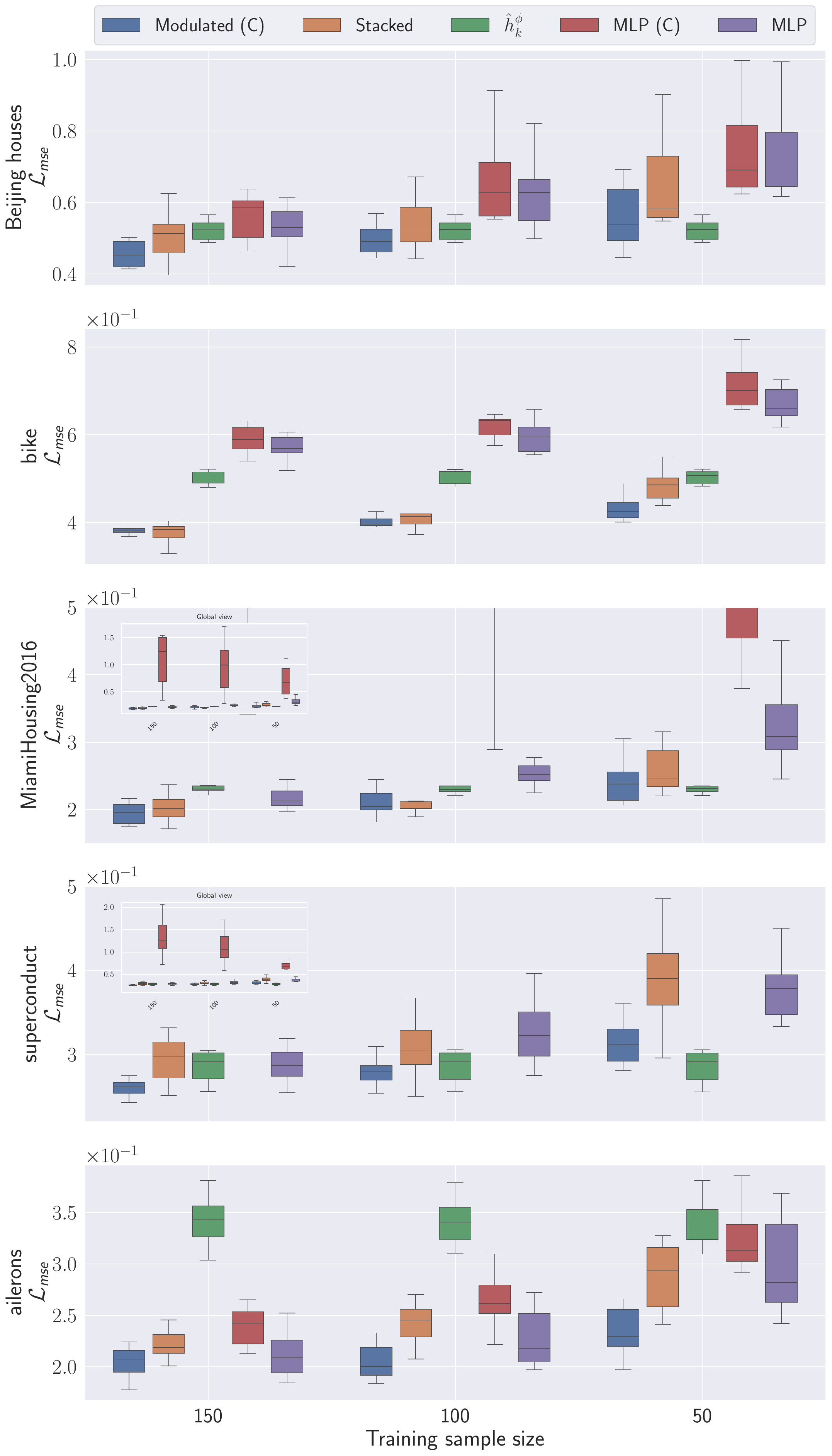}
    \caption{Evolution of $\mathcal{L}_{\textit{mse}}$ w.r.t. training sample size, on all real-world problems. Boxplots summarize results on the test set, over 10  randomly selected datasets.}
    \label{fig:all_problems_mse}
\end{figure}

\paragraph{Miami housing dataset}
This dataset is composed of samples of single-family homes sold in Miami in 2016 \cite{openml_miamihousing2016}, relating living area to their sale price, along with additional location and distance information, for a total of 14 features \cite{grinsztajn2022tree}. We used the three most important features as $\x_k$, namely the distance to the nearest sub-center, the distance to the business district and the total floor area.

\paragraph{Superconduct dataset}
This dataset contains quantitative values about properties of superconductors \cite{superconductivty_data_464}, for a total of 79 features, and the goal is to predict the critical temperature of a given superconductor \cite{grinsztajn2022tree}. We decided to use the three most important variables as $\x_k$. 

\paragraph{Ailerons dataset}
In this problem, the goal is to predict the control action on the ailerons of an F16 aircraft \cite{openml_ailerons}, from a series of attributes (33) describing the state of the plane \cite{grinsztajn2022tree}. As done before, we decided to use the three most important variables as $\x_k$.

\subsubsection{Discussion of the results}

We can observe in Figure \ref{fig:all_problems_mse} that with 150 training samples, our regularized modulated approach (blue) performs systematically better than a classical MLP  with standard regularization (purple), except on the ailerons dataset where both seem to perform equivalently. The latter case indicates that there seems to be enough training points to train a decent model with no further regularization. Furthermore, our method generally outperforms stacked modeling (orange), or at least performs on par. Still, the greater gap between the performance of both methods on the superconduct and ailerons datasets suggests that the higher the number of features, the less robust are the models obtained with stacked learning. It is also worth noting that the M-plot estimator $\hat{h}_k^\phi$ (green) consistently performs worse than our approach. For all training sizes, the MLP regularized with $\mathcal{L}_M$ (red) mostly performs worse than the latter, which highlights that $\mathcal{L}_M$ is not powerful enough alone.

With 100 training samples, the gap w.r.t. the uninformed MLP (purple) now looks clearer, and the difference in performance against stacked modeling remains similar. Interestingly, the performance of our model on the ailerons dataset is roughly identical to its performance after training on 150 training samples, which is definitely not the case for stacked learning nor for the other baselines that all suffered a decrease in performance.

Finally, under very scarce data conditions (50 training samples), we can observe that our method generally outperforms all other baselines (the performance gap with stacked modeling being also easier to notice). An exception is the M-plot estimator which performs better or on par with our regularized modulated approach on some problems, such as the superconduct problem. For the latter, this could be explained by the fact that in this specific setting, the number of features is greater than the number of training samples. That being said, while with 50 training points $\hat{h}_k^\phi$ could sometimes be a better choice, this is certainly not the case with larger training set sizes.

\subsection{Ablation study}
In this section, we study the impact of both our modulated architecture as well as the introduction of the regularization constraint $\mathcal{L}_M$ in the training loss. For that purpose, we consider the following baselines:
\begin{itemize}
    \item Residual learning, where $h^\theta(\x) = \hat{h}_k^\phi(\x_k) + \beta^{\theta_\beta}(\x)$, trained with $\mathcal{L}_{mse}$,
    \item Residual learning (C), trained with $\mathcal{L} = \mathcal{L}_{mse} + \lambda_M \mathcal{L}_M$,
    \item Modulated learning, where $h^\theta(\x) = (1 + \gamma^{\theta_\gamma}(\x)) \cdot \hat{h}_k^\phi(\x_k) + \beta^{\theta_\beta}(\x)$, trained with $\mathcal{L}_{mse}$,
    \item $\hat{h}_k^\phi$, the M-plot estimator.
\end{itemize}

To limit the amount of discussion, we decided to train models on 100 training samples, as it represents an intermediate training size encountered in the previous experiments.

\begin{figure}
    \centering
    \includegraphics[width=\linewidth]{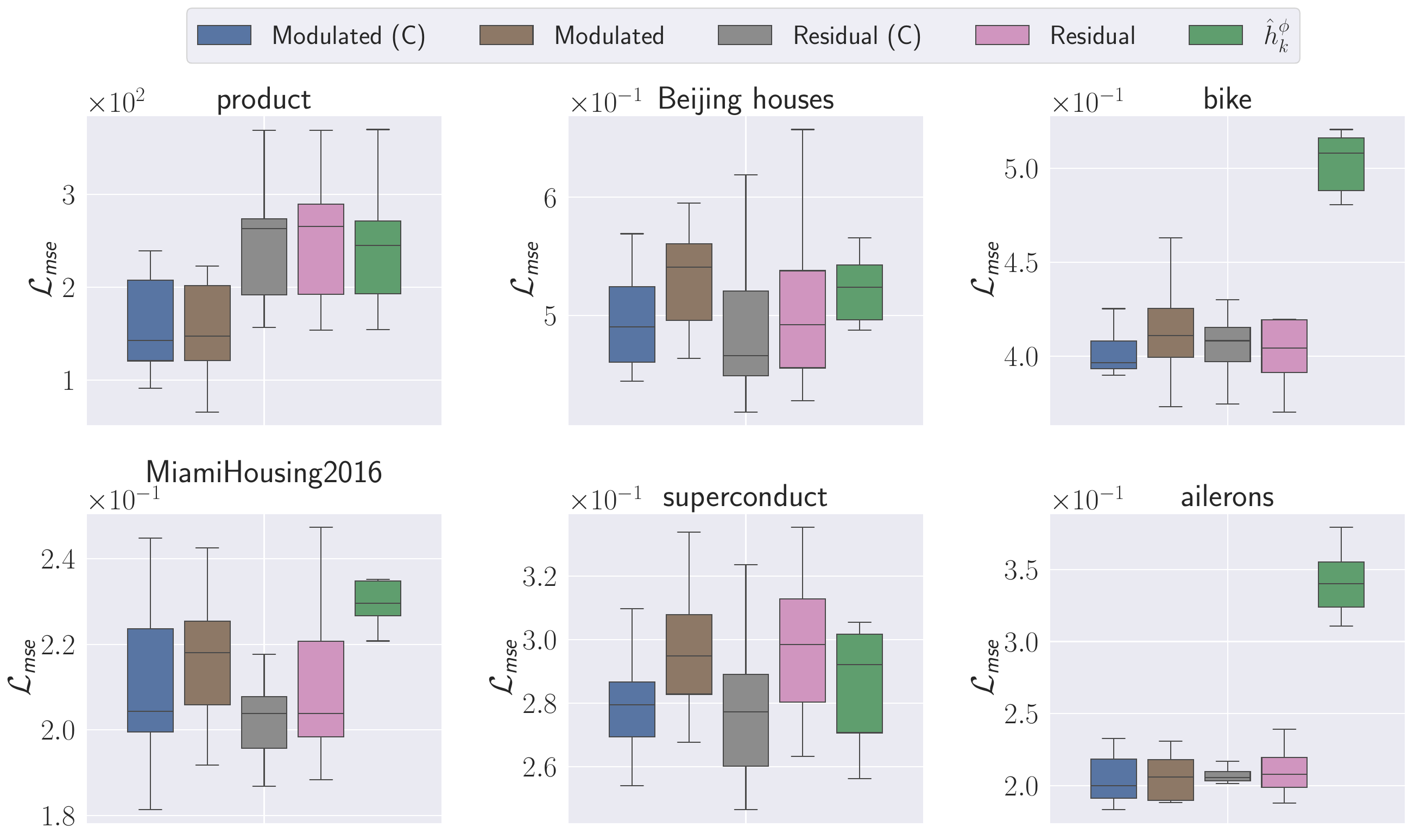}
    \caption{Evolution of $\mathcal{L}_{\textit{mse}}$ on all problems. Boxplots summarize results on the test set, over 10 randomly selected datasets, for a training size of 100 samples.}
    \label{fig:all_ablation_mse}
\end{figure}
In Figure \ref{fig:all_ablation_mse}, we can observe that constraining the model with $\mathcal{L}_M$ (blue and grey) helps to reduce errors in comparison with the non-regularized counterparts (brown and pink). For both the product and ailerons problems, the constraint yields equally-performing models, which could indicate that models have access to sufficient training data not to require regularization. The modulation architecture seems necessary for the product problem, as we observe that residual learning does not perform better than the M-plot estimator. Regarding the other problems, modulation does not seem as important. Still, for the superconduct dataset, avoiding the multiplicative modulation appears to perform slightly better, whereas for the bike problem, the modulation seems slightly more appropriate. Results on the Miami housing dataset tend to indicate that the problem structure could be additive. 

\begin{figure}
    \centering
    \includegraphics[width=\linewidth]{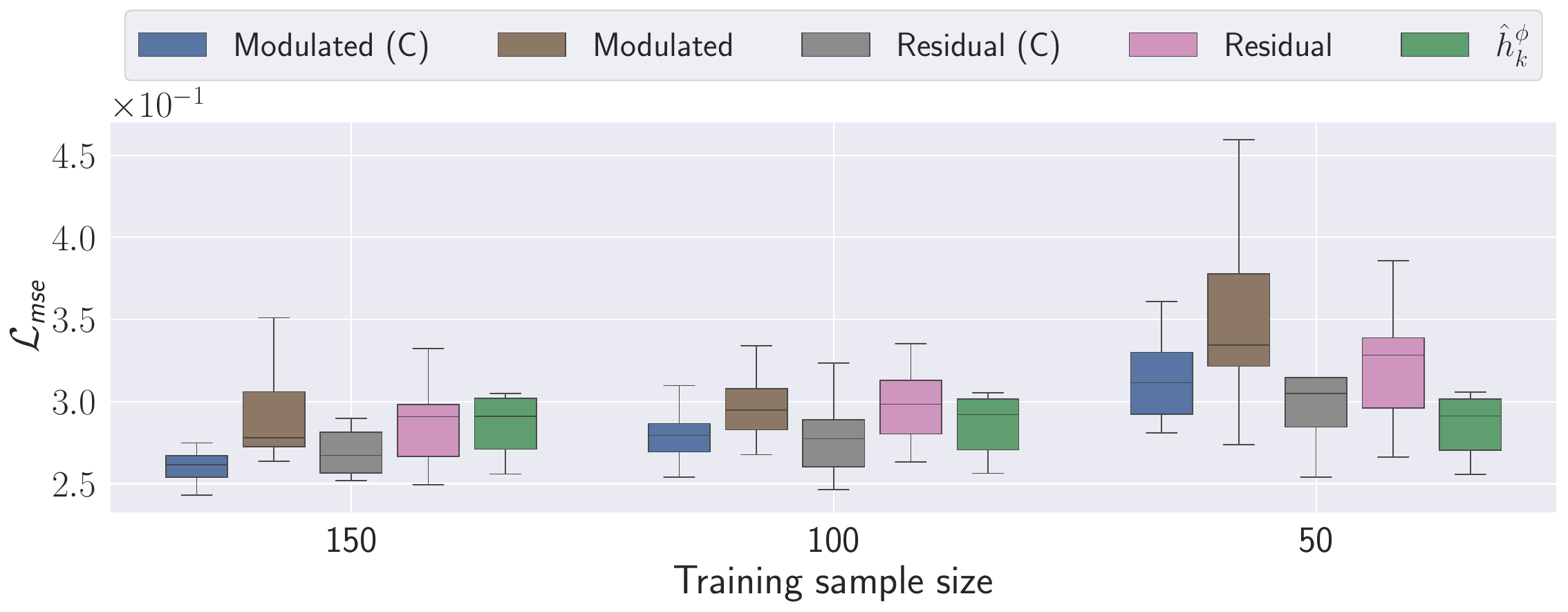}
    \caption{Evolution of $\mathcal{L}_{\textit{mse}}$ w.r.t. training sample size, on the superconduct problem. Boxplots summarize results on the test set, over 10 randomly selected datasets.}
    \label{fig:superconduct_ablation_mse}
\end{figure}
In Figure \ref{fig:superconduct_ablation_mse}, we display the evolution of the modulated and regularized baselines on the superconduct problem for each training sample size. With even scarcer training data (50), we notice that the regularized residual model still mildly outperforms our regularized modulated approach; but, more importantly, we observe that neither modulated nor residual learning perform better than the M-plot estimator. However, with a few more samples (150), the trend is inverted as our approach is now the best-performing method. This can be explained by looking at the performance of the M-plot estimator $\hat{h}_k^\phi$.  Indeed, it is already a good approximator of the true data relationship as could also be observed in Figure \ref{fig:all_problems_mse}. Hence, with too few training points (and even more with that many features) the modulating functions rather fit noise than the true signal, hence residual learning methods may perform better as they are actually more regularized by construction. Nevertheless, adding samples to the training data seems to favor the modulated architecture.

\section{Conclusion}
In a setting where one has access to large amounts of auxiliary data on a restricted subset of inputs but limited complete training data, we derive a method that fits a model on the former (the marginal plot) and modulates its output on the latter through specific shifting and scaling functions regularized to preserve the marginal plot. On a series of regression problems, we empirically validate the benefits of such approach under varying conditions of data scarcity. We also study the interest of both modulation and M-plot regularization. On the one hand, we conclude that for architectures using the M-plot as a backbone, regularization is a central part to reduce overfitting. On the other hand, the type of modulation, i.e., strictly additive or multiplicative, depends on the unknown structure of the data, although the latter has proven to be of interest in some problems. 

While we have only tested our approach by fitting a marginal model on the large training sample, the framework remains entirely valid if one has instead access to prior knowledge in the form of a predictive model based on a subset of features of interest. The performance of the final model would then be dependent on the quality of this prior model, and it would be interesting to validate this idea on practical problems. As future work, we would be interested in conducting a thorough study and comparison of the different combinations of modulation and regularization against training set size, number of features of interest and their nature (importance) in order to fully characterize the method along with its working conditions. Furthermore, it would have been insightful to compare to classical transfer learning techniques that would fine-tune the M-plot estimator, but it would also be interesting to study transfer learning approaches combined with this modulation setting.

\begin{credits}

\subsubsection{\discintname}
The authors have no competing interests to declare that are
relevant to the content of this article.
\end{credits}

\bibliographystyle{splncs04}
\bibliography{bibliography}


\end{document}